\documentclass[11pt]{article}

\usepackage[a4paper,margin=2.5cm]{geometry}
\usepackage[T1]{fontenc}
\usepackage{lmodern}
\usepackage{microtype}
\usepackage{amsmath,amssymb}
\usepackage{graphicx}
\usepackage{booktabs}
\usepackage{float}
\usepackage{multirow}
\usepackage{siunitx}
\usepackage{xcolor}
\usepackage[numbers,sort&compress]{natbib}
\usepackage[hidelinks]{hyperref}
\usepackage{cleveref}
\usepackage{tikz}
\usetikzlibrary{arrows.meta,fit}

\graphicspath{{../results/figures/}{figures/}}

\title{When Does a Small VLA Pay Off?\\
  \large A Controlled Study of SmolVLA, Diffusion Policy and ACT on PushT and ALOHA}
\author{Aniello Raffaele Patrone\\Independent Researcher}
\date{}

\begin{document}
\maketitle

\begin{abstract}
Vision-language-action (VLA) models promise general robot policies built on pretrained vision-language models, and
small ones such as SmolVLA (450M parameters) are built to be fine-tuned and run on a single consumer GPU. Many
practitioners, however, need one narrow task learned from a few hundred demonstrations. We test whether a small VLA
pays off there, comparing SmolVLA with Diffusion Policy and ACT trained from scratch on two simulated tasks, PushT and ALOHA transfer cube, with up to four training seeds, shared evaluation
start positions and paired significance tests. Three findings stand out. First, the ranking depends on what is held
equal: at equal training steps SmolVLA wins clearly on PushT (42\% vs.\ 10\% success), while at equal training compute
its default recipe falls behind Diffusion Policy (45\% vs.\ 60\%, not significant). Second, the frozen vision encoder
decides the outcome: on PushT's small synthetic images it limits both success and robustness, and unfreezing it
yields the best policy (68\%), while on ALOHA's rendered 3D scenes the frozen encoder already matches ACT. Third, a
frozen encoder is dominated by fine pixel detail: blurring the input in training and evaluation raises frozen
SmolVLA on ALOHA transfer cube from 74\% to 89\%, holds across a fourfold range of filter widths, makes the policy
more robust to pixel noise, points the same way on ALOHA insertion (16\% to 23\%, not significant) and, as
predicted, has no effect on PushT, whose images lack such detail. We release code,
configurations and per-episode results at \url{https://github.com/nellopai/pusht-vla}.
\end{abstract}

\section{Introduction}
\label{sec:intro}
Vision-language-action (VLA) models promise general-purpose robot policies: a vision-language model pretrained on
web-scale data is extended to output actions and fine-tuned on robot
demonstrations~\citep{brohan2023rt2,kim2024openvla,black2024pi0}. Most results are reported for large models on
large GPUs and on multi-task benchmarks. Many practitioners, however, have a different problem: one task, a few
hundred demonstrations and a single consumer GPU. Small VLAs such as SmolVLA~\citep{shukor2025smolvla}, with 450M
parameters, are designed for exactly this setting. Do they pay off there, compared with a specialist policy trained
from scratch?

We study this question mainly on PushT, the narrow, single-instruction task on which Diffusion
Policy~\citep{chi2023diffusionpolicy} was introduced. This is the setting where a specialist should be strongest,
which makes it a useful lower bound on the value of VLA pretraining. We compare SmolVLA with Diffusion Policy
under controlled budgets: equal training steps, equal training cost and equal data, with three training seeds,
shared evaluation start positions and paired significance tests; ACT~\citep{zhao2023act} serves as a second
specialist. We then repeat the main comparison on a second
task with very different images, the ALOHA transfer cube~\citep{zhao2023act} (rendered 3D scenes, two arms), against
Diffusion Policy and ACT, the specialist designed for it, to test which of the PushT findings depend on the images.

The answer depends on what is held equal and on how each method is configured. At equal steps SmolVLA learns much
faster and needs fewer demonstrations. With its default fine-tuning recipe, which keeps the vision-language
backbone frozen, it collapses without its training instruction and under pixel noise, and at equal training
compute the specialist matches it. We trace both the moderate success and the fragility to the frozen vision
encoder: adapting only this encoder yields the most accurate and most robust policy on PushT, ahead of the
specialist at equal compute (not significantly). In the other direction, Diffusion Policy's high inference cost turns out to be
a property of its default sampler, not of the method. Defaults mislead in both directions. On ALOHA the picture
changes: the frozen recipe already matches ACT and adapting the encoder brings nothing, also when ALOHA's images are
reduced to PushT's resolution, so whether to adapt the encoder depends on what the images show, not on their size.
There, the frozen recipe even improves from 74\% to 89\% success when its input is blurred in training and evaluation:
its full-resolution features are dominated by fine pixel detail, and removing it helps, while pixel-noise
augmentation and a codec mismatch do not explain the gain. On a second ALOHA task, peg insertion, the same blur
points the same way (16\% to 23\%), but the gain is not significant with three seeds. Neither ACT nor the blur carries over between the
tasks: ACT, level with the best policies on ALOHA, is the weakest on PushT, and the blur rule scaled to PushT's
images changes nothing there. For readers from computer vision, the central findings
are about transfer: a frozen vision encoder pretrained on natural images serves small synthetic renderings poorly
and must be adapted, serves rendered 3D scenes well, and even there profits from a simple low-pass filter on its
input.

\paragraph{Contributions.}
\begin{enumerate}
  \item A controlled comparison of a small VLA and two specialists on two tasks under equal steps, equal training
        cost and equal data, with up to four seeds, shared evaluation starts and paired tests, showing that the
        ranking depends on what is held equal.
  \item An attribution of SmolVLA's limits on PushT to its frozen vision encoder, for success and robustness, and a
        second task (ALOHA transfer cube) on which the frozen encoder suffices, also at PushT's resolution: whether
        to adapt the encoder depends on the image domain, not on image size.
  \item A tested mechanism for a frozen encoder's sensitivity to fine detail: a blur at full resolution gives $+11$
        to $+15$ points across a fourfold range of widths and $+22$ points under pixel noise, with noise augmentation
        and a codec mismatch ruled out; on a second ALOHA task it points the same way ($+7$ points, not significant),
        and on PushT, whose images lack such detail, the same rule has no effect.
  \item Deployment pitfalls quantified: instruction fallback, chunk length, sampling steps and latency at
        batch size~1.
  \item A fully reproducible pipeline on LeRobot \citep{cadene2024lerobot}.
\end{enumerate}

\section{Background and related work}
\label{sec:background}
\paragraph{Imitation learning and action chunking.}
In behaviour cloning a policy is trained by supervised learning to reproduce the actions of human
demonstrations from the corresponding observations. Small errors compound at test time, because the policy
drifts into states the demonstrations never visited~\citep{ross2011dagger}; offline losses therefore say little about closed-loop
performance, and policies must be evaluated by rollouts. Predicting a chunk of future actions and executing
several of them before replanning~\citep{zhao2023act} reduces the number of decisions per episode and makes the
policy's behaviour temporally consistent.

\paragraph{Diffusion Policy.}
Demonstrations are often \emph{multimodal}: from the same observation, a demonstrator may go around an obstacle
on the left or on the right. A policy trained with a mean-squared-error loss predicts the average of both modes,
which is neither. Diffusion Policy~\citep{chi2023diffusionpolicy} instead models the distribution of action
chunks with a denoising diffusion model~\citep{ho2020ddpm}: starting from Gaussian noise, a network conditioned
on the observation removes noise step by step until a clean chunk remains, and the starting noise selects one of
the modes. The original work uses a 1D temporal U-Net over the action sequence with FiLM conditioning on image
features (\cref{fig:diffusion-policy}), and notes that deterministic samplers such as DDIM~\citep{song2021ddim} reduce the number of denoising
steps at inference.

\paragraph{Vision-language-action models.}
VLAs build robot policies on top of vision-language models pretrained on web-scale data, so that visual and
linguistic knowledge transfers to control and a single model can follow many instructions. RT-2 and
OpenVLA~\citep{brohan2023rt2,kim2024openvla} express actions as tokens of the language model; $\pi_0$~\citep{black2024pi0}
adds a separate action expert trained with flow matching~\citep{lipman2023flowmatching}, which learns a velocity
field that transports noise to data along nearly straight paths and therefore needs few integration steps.
SmolVLA~\citep{shukor2025smolvla} follows this design at a size that fits consumer hardware: a compact
vision-language model (SmolVLM2, with a SigLIP vision encoder~\citep{zhai2023siglip}) whose language decoder is
truncated to its first layers, and a small action expert that cross-attends to the decoder's features
(\cref{fig:architecture}). It was
pretrained on community datasets of real robot episodes and is meant to be fine-tuned on a target task, by
default with the vision-language backbone frozen. Its authors also propose asynchronous inference, which
decouples action prediction from execution.

\paragraph{Frequency sensitivity of vision models.}
Image classifiers rely on high-frequency image components that are almost imperceptible to
humans~\citep{wang2020highfrequency}, and common robustness methods shift this balance: Gaussian data augmentation
and adversarial training improve robustness to high-frequency corruptions but reduce it for low-frequency
ones~\citep{yin2019fourier}. Both studies concern classifiers trained end to end, mostly convolutional networks. We
observe a related effect for a frozen vision-transformer encoder used as the input of a robot policy, where it
affects closed-loop success rather than classification accuracy (\cref{sec:aloha}).

\paragraph{Instruction sensitivity.}
Language models are known to be sensitive to the exact wording of their prompts, and fine-tuning on a single
prompt template transfers poorly to others. For VLAs the instruction is an input like the image; a recent study
shows that a trigger word planted in a few poisoned SmolVLA training episodes can take over the policy's
behaviour~\citep{buhler2026imperio}.

\paragraph{Evaluation practice.}
Robot-learning results are noisy: success rates are measured on a finite number of episodes, and training runs
with different seeds can differ substantially, as shown for deep reinforcement
learning~\citep{henderson2018deeprl}. We therefore evaluate every policy on the same start positions, train three
seeds per headline configuration, report confidence intervals~\citep{wilson1927} and correct for multiple
comparisons~\citep{holm1979}.

\section{Experimental setup}
\label{sec:setup}
We evaluate on two simulated manipulation tasks with very different images: PushT, a 2D pushing task with small
synthetic top-down images, and the ALOHA transfer cube, a bimanual task with rendered 3D scenes. Most experiments use
PushT; ALOHA tests which of the findings depend on the images.

\begin{figure}[t]
  \centering
  \includegraphics[width=0.65\linewidth]{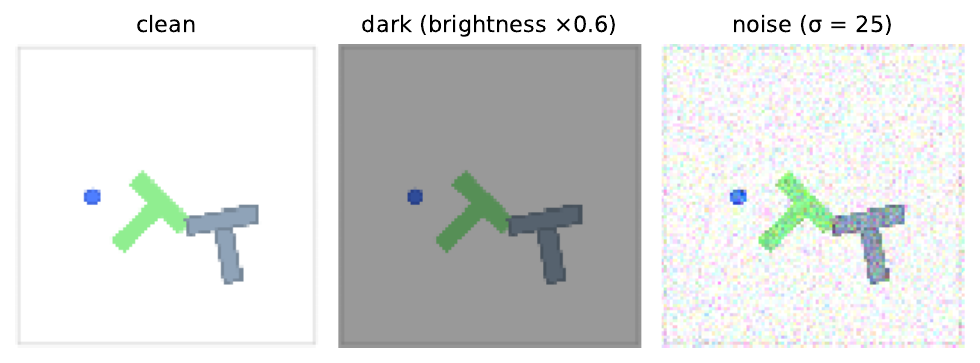}
  \caption{A PushT observation as the policies receive it ($96\times96$, first evaluation start position). The agent
  (blue dot) must push the grey T-shaped block onto the green target. Left: clean, as in training. Middle and right:
  the test-time perturbations of \cref{sec:frozen}, never seen in training.}
  \label{fig:pusht}
\end{figure}

\paragraph{First task: PushT.}
PushT~\citep{chi2023diffusionpolicy} is a 2D simulated manipulation task: a circular agent must push a
T-shaped block into a fixed target pose. The policy observes a $96\times96$ RGB top-down image and the agent's
2D position, and outputs the agent's next target position, which a PD controller tracks; control runs at
10\,Hz. An episode succeeds when the block covers more than 95\% of the target area (\cref{fig:pusht}) and ends after success or
300 steps. We use the \texttt{lerobot/pusht} dataset: 206 human demonstrations with 25{,}650 frames. For the
low-data experiments we draw random subsets of 21 (10\%) and 103 (50\%) demonstrations with a fixed seed; the
50\% subset contains the 10\% subset, and both policies train on exactly the same episodes.

\paragraph{Second task: ALOHA transfer cube.}
The ALOHA transfer-cube task~\citep{zhao2023act} is simulated in MuJoCo: two 6-DoF arms with grippers must pick up a
cube with the right arm and hand it over to the left. The policy observes one $480\times640$ rendered 3D view from above
the table and the 14 joint positions, and outputs 14 target joint positions at 50\,Hz; an episode lasts 400 steps and
succeeds when the cube has been handed over (the simulator's reward reaches its final stage, 4). We use the
\texttt{lerobot/aloha\_sim\_transfer\_cube\_human} dataset: 50 human demonstrations, 20{,}000 frames, one instruction
(``Pick up the cube with the right arm and transfer it to the left arm.''). For one test only, whether the blur of
\cref{sec:aloha-blur} carries over to another ALOHA task, we also use ALOHA insertion
(\texttt{lerobot/aloha\_sim\_insertion\_human}: 50 human demonstrations of 500 steps, one instruction, ``Insert the
peg into the socket.''): each arm grasps one part, and the episode succeeds when the peg is inserted into the socket.

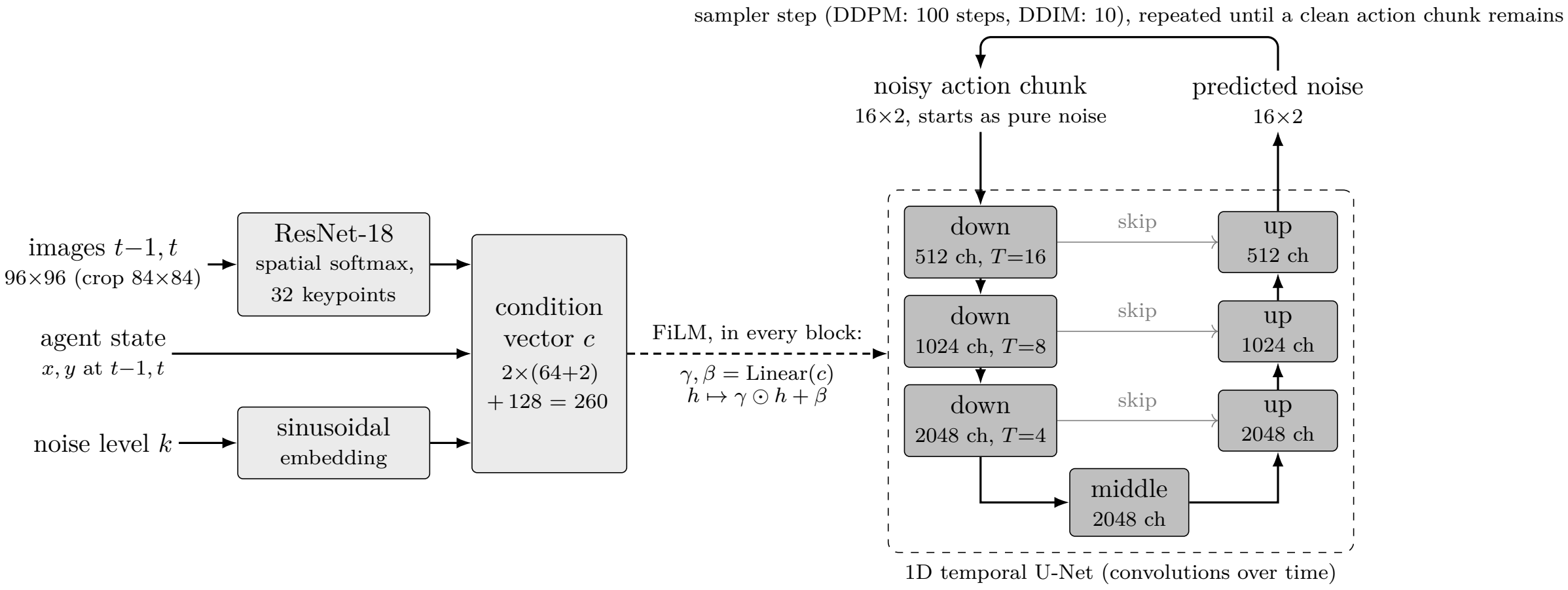
\begin{figure}[H]
  \centering
  \resizebox{\linewidth}{!}{
\begin{tikzpicture}[
    font=\small,
    box/.style={draw, rounded corners=2pt, minimum height=0.8cm, align=center, inner sep=4pt},
    enc/.style={box, fill=black!8},
    unet/.style={box, fill=black!25, minimum width=1.6cm},
    io/.style={align=center, inner sep=2pt},
    arr/.style={-{Latex[length=2mm]}, thick},
  ]
  \node[io] (img)   at (0, 3.0) {images $t{-}1, t$\\[-1pt]\scriptsize $96{\times}96$ (crop $84{\times}84$)};
  \node[io] (state) at (0, 1.8) {agent state\\[-1pt]\scriptsize $x,y$ at $t{-}1, t$};
  \node[io] (k)     at (0, 0.6) {noise level $k$};
  \node[enc, text width=2.3cm] (resnet) at (3.1, 3.0) {ResNet-18\\[-1pt]\scriptsize spatial softmax, 32 keypoints};
  \node[enc, text width=2.3cm] (emb)    at (3.1, 0.6) {sinusoidal\\[-1pt]\scriptsize embedding};
  \node[enc, text width=1.8cm, minimum height=3.2cm] (cond) at (6.0, 1.8)
    {condition\\vector $c$\\[3pt]\scriptsize $2{\times}(64{+}2)$\\[-1pt]\scriptsize $+\,128 = 260$};
  \draw[arr] (img) -- (resnet);
  \draw[arr] (resnet.east) -- (resnet.east -| cond.west);
  \draw[arr] (state) -- (state -| cond.west);
  \draw[arr] (k) -- (emb);
  \draw[arr] (emb.east) -- (emb.east -| cond.west);

  \node[unet] (d1) at (11.8, 3.3) {down\\[-1pt]\scriptsize 512 ch, $T{=}16$};
  \node[unet] (d2) at (11.8, 2.1) {down\\[-1pt]\scriptsize 1024 ch, $T{=}8$};
  \node[unet] (d3) at (11.8, 0.9) {down\\[-1pt]\scriptsize 2048 ch, $T{=}4$};
  \node[unet] (mid) at (13.8, -0.2) {middle\\[-1pt]\scriptsize 2048 ch};
  \node[unet] (u3) at (15.8, 0.9) {up\\[-1pt]\scriptsize 2048 ch};
  \node[unet] (u2) at (15.8, 2.1) {up\\[-1pt]\scriptsize 1024 ch};
  \node[unet] (u1) at (15.8, 3.3) {up\\[-1pt]\scriptsize 512 ch};
  \draw[arr] (d1) -- (d2); \draw[arr] (d2) -- (d3);
  \draw[arr] (d3) |- (mid); \draw[arr] (mid) -| (u3);
  \draw[arr] (u3) -- (u2); \draw[arr] (u2) -- (u1);
  \foreach \a/\b in {d1/u1, d2/u2, d3/u3} \draw[->, gray] (\a) -- node[above, font=\scriptsize, text=gray] {skip} (\b);
  \node[draw, dashed, rounded corners=4pt, inner sep=6pt, fit=(d1)(d3)(mid)(u1)(u3),
        label={[font=\scriptsize]below:1D temporal U-Net (convolutions over time)}] (unetframe) {};

  \draw[arr, densely dashed] (cond.east) -- node[above, font=\scriptsize, align=center]
    {FiLM, in every block:} node[below, font=\scriptsize, align=center]
    {$\gamma,\beta=\mathrm{Linear}(c)$\\[-1pt]$h\mapsto\gamma\odot h+\beta$} (cond.east -| unetframe.west);

  \node[io] (xin) at (11.8, 5.2) {noisy action chunk\\[-1pt]\scriptsize $16{\times}2$, starts as pure noise};
  \node[io] (eps) at (15.8, 5.2) {predicted noise\\[-1pt]\scriptsize $16{\times}2$};
  \draw[arr] (xin) -- (d1);
  \draw[arr] (u1) -- (eps);
  \draw[arr, rounded corners=4pt] (eps.north) -- ++(0, 0.45) -| node[pos=0.25, above, font=\scriptsize]
    {sampler step (DDPM: 100 steps, DDIM: 10), repeated until a clean action chunk remains} (xin.north);
\end{tikzpicture}}
  \caption{Diffusion Policy as used in this study. A ResNet-18 encodes the last two images; together with the agent
  states and an embedding of the noise level they form a condition vector $c$. The 1D temporal U-Net receives the noisy
  action chunk as input and $c$ through FiLM: in every block, a block-specific linear layer maps $c$ to a per-channel
  scale $\gamma$ and shift $\beta$, applied identically at every time step. The U-Net predicts the noise in the chunk;
  the sampler (DDPM with 100 steps, or DDIM with 10) repeats this until a clean chunk of 16 actions remains.}
  \label{fig:diffusion-policy}
\end{figure}

\paragraph{Policies.}
\emph{Diffusion Policy}~\citep{chi2023diffusionpolicy} (263M parameters) encodes the last two observations with
a ResNet-18 (trained from scratch, group normalisation, spatial-softmax keypoints, random $84\times84$ crops during
training) and conditions a 1D temporal U-Net on these features via FiLM~\citep{perez2018film}: the image
features, the agent states and an embedding of the noise level form a condition vector, which a block-specific linear
layer turns into a per-channel scale and shift of every U-Net block (\cref{fig:diffusion-policy}). The U-Net denoises a chunk of 16 future
actions with DDPM~\citep{ho2020ddpm} (100 steps); 8 actions are executed before the next chunk is predicted.
As an external reference we also evaluate the pretrained \texttt{lerobot/diffusion\_pusht} model, trained by the
LeRobot authors for 200k steps at batch size 64.

\begin{figure}[H]
  \centering
  \resizebox{\linewidth}{!}{
\begin{tikzpicture}[
    font=\small,
    box/.style={draw, rounded corners=2pt, minimum height=0.8cm, align=center, inner sep=4pt},
    frozen/.style={box, fill=black!8},
    expert/.style={box, fill=black!25},
    io/.style={align=center, inner sep=2pt},
    arr/.style={-{Latex[length=2mm]}, thick},
  ]
  \node[io] (img)   at (0, 2.4) {image\\[-1pt]\scriptsize $96{\times}96 \to 512{\times}512$};
  \node[io] (txt)   at (0, 1.2) {instruction};
  \node[io] (state) at (0, 0.0) {state\\[-1pt]\scriptsize agent $x,y$};

  \node[frozen, minimum width=2.6cm] (vis) at (3.1, 2.4) {vision encoder\\[-1pt]\scriptsize SigLIP, 87M};
  \node[frozen, minimum width=2.6cm] (tok) at (3.1, 1.2) {tokenizer};
  \node[frozen, minimum width=2.6cm] (sp)  at (3.1, 0.0) {state projection};
  \node[frozen, minimum width=1.6cm] (con) at (5.6, 2.4) {connector\\[-1pt]\scriptsize 64 tokens};

  \node[frozen, text width=2.3cm, minimum height=3.2cm] (lm) at (8.3, 1.2)
    {language model\\[-1pt]\scriptsize SmolLM2,\\[-1pt]\scriptsize first 16 layers\\[2pt]\scriptsize image, text and\\[-1pt]\scriptsize state tokens\\[-1pt]\scriptsize attend jointly};

  \node[expert, text width=2.8cm, minimum height=1.4cm] (ae) at (12.9, 1.2)
    {action expert\\[-1pt]\scriptsize ${\sim}$100M, flow matching,\\[-1pt]\scriptsize 10 integration steps};
  \node[io] (noise) at (12.9, 3.0) {noise};
  \node[io] (act)   at (12.9, -0.6) {action chunk\\[-1pt]\scriptsize 50 actions};

  \draw[arr] (img) -- (vis);
  \draw[arr] (vis) -- (con);
  \draw[arr] (con.east) -- (con.east -| lm.west);
  \draw[arr] (txt) -- (tok);
  \draw[arr] (tok) -- (lm.west |- tok);
  \draw[arr] (state) -- (sp);
  \draw[arr] (sp.east) -- (sp.east -| lm.west);
  \draw[arr] (lm) -- node[above, font=\scriptsize] {features} node[below, font=\scriptsize] {(KV cache)} (ae);
  \draw[arr] (noise) -- (ae);
  \draw[arr] (ae) -- (act);

  \node[align=left, anchor=north west, font=\scriptsize] at (-0.6, -0.9) {%
    \tikz\node[expert, minimum height=0.25cm, minimum width=0.4cm, inner sep=0pt]{}; trained in every recipe \quad
    \tikz\node[frozen, minimum height=0.25cm, minimum width=0.4cm, inner sep=0pt]{}; frozen by default\\[2pt]
    Recipes: \emph{default} trains the action expert (100M);
    \emph{+ vision encoder} (186M); \emph{+ language model} (306M); \emph{everything unfrozen} (393M).};
\end{tikzpicture}}
  \caption{SmolVLA as used in this study. The image, the instruction and the agent state become tokens that the
  truncated language model processes jointly; the action expert generates a chunk of 50 actions from noise by flow
  matching, cross-attending to the language model's features. The default fine-tuning recipe trains only the action
  expert; our variants additionally unfreeze the vision encoder, the language model, or both.}
  \label{fig:architecture}
\end{figure}
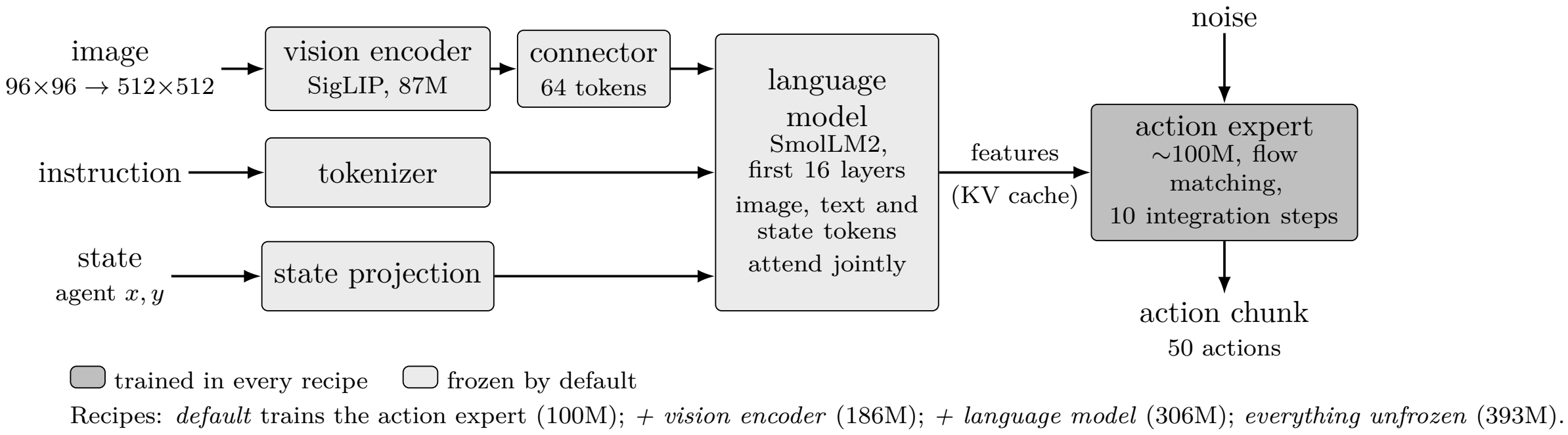

\emph{SmolVLA}~\citep{shukor2025smolvla} (450M parameters, \texttt{lerobot/smolvla\_base}) consists of a SigLIP
vision encoder~\citep{zhai2023siglip}, a connector that compresses each image to 64 tokens, the first 16 layers of
a SmolLM2 language decoder that processes image, instruction and state tokens jointly, and an action expert of
about 100M parameters that generates a chunk of 50 actions by flow matching~\citep{lipman2023flowmatching} with 10
integration steps (\cref{fig:architecture}). The PushT image is resized with padding to $512\times512$ and fed as
the first camera; the 2D state and action are padded to 32 dimensions internally. Every demonstration carries the
same instruction, ``Push the T-shaped block onto the T-shaped target.'' In SmolVLA's default recipe only the
action expert is trained (about 100M trainable parameters); we additionally train variants with the language
model unfrozen (306M), the vision encoder unfrozen (186M) and everything unfrozen (393M). Unless stated otherwise,
SmolVLA executes 8 actions per chunk, like Diffusion Policy.

\emph{ACT}~\citep{zhao2023act} (52M parameters), the policy introduced with the ALOHA task, encodes
the image with an ImageNet-pretrained ResNet-18 and predicts a chunk of 100 actions with a transformer
encoder-decoder, trained as a conditional VAE. We use LeRobot's default configuration, tuned for ALOHA, and change
only the batch size (32, as for the other PushT policies, instead of 8) and the number of executed actions on PushT: 8, like the other policies, instead of all 100 (10\,s open loop at
10\,Hz), which we report as an ablation.

\paragraph{Training.}
All PushT runs use batch size 32 and the LeRobot defaults for each policy otherwise: Adam with learning rate $10^{-4}$ and a
cosine schedule with 500 warm-up steps for Diffusion Policy; AdamW with learning rate $10^{-4}$, 1000 warm-up steps
and cosine decay to $2.5\times10^{-6}$ for SmolVLA. The standard budget is 20k steps. For the equal-cost
comparisons we train Diffusion Policy for 80k and 140k steps and frozen SmolVLA for 40k steps. The learning rate
always decays over the planned run length, so we compare whole runs, never checkpoints taken from schedules of
different length. ACT uses AdamW with a constant learning rate of $10^{-5}$ (LeRobot default); we train it for 200k
steps, and since its learning rate does not decay, its 20k-step checkpoint is the equal-steps result.

\paragraph{Policies and training on ALOHA.}
We repeat the main comparison with four policies, three seeds each.
\emph{ACT}~\citep{zhao2023act}, the policy ALOHA was introduced with, is trained from scratch with the recipe of
the LeRobot checkpoint \texttt{lerobot/act\_aloha\_sim\_transfer\_cube\_human} (batch size 8, 100k steps, chunks of
100 actions), which we also evaluate as a reference. \emph{Diffusion Policy} keeps its PushT architecture; the image
is resized to $240\times320$ and randomly cropped to $216\times288$, and its chunk lengths keep their PushT
durations: 80 predicted and 40 executed actions (1.6\,s and 0.8\,s at 50\,Hz). \emph{SmolVLA} is trained frozen
(default recipe) and with the vision encoder unfrozen, and executes 40 actions per chunk (0.8\,s, the duration of 8
actions at PushT's 10\,Hz); 8 actions per chunk are an ablation. Diffusion Policy and SmolVLA train for 20k steps at
batch size 32, Diffusion Policy additionally for 60k steps for the equal-cost comparison. Measured alone on the 48\,GB
GPU, one step costs 0.067\,s for ACT (batch 8), 0.152\,s for Diffusion Policy, 0.277\,s for frozen SmolVLA and
0.480\,s with the vision encoder unfrozen; a full run thus costs about 6{,}700\,s for ACT, 3{,}000\,s for Diffusion
Policy at 20k steps, 5{,}500\,s for frozen SmolVLA and 9{,}600\,s for the unfrozen variant.

\paragraph{Evaluation.}
Policies are evaluated by rollouts in the simulator, not by loss on held-out demonstrations. Each evaluation runs
100 episodes from fixed environment seeds 1000--1099, the same start positions for every policy and checkpoint. We
report the success rate with a 95\% Wilson interval~\citep{wilson1927} and the average maximum coverage, which
also measures progress in failed episodes (on ALOHA: the average maximum reward stage, 0--4). Checkpoints are evaluated at fixed steps chosen before training; we
never select checkpoints on the evaluation seeds. For robustness we perturb every rendered observation at test
time, either darkening it (brightness $\times0.6$) or adding Gaussian pixel noise ($\sigma=25$ on a 0--255 scale);
neither appears in training.

\paragraph{Statistics.}
Every headline configuration is trained with three seeds (1000, 2000, 3000), and the two configurations of the
main equal-cost comparison with a fourth (4000); results are reported as mean $\pm$ standard deviation over seeds. For nine comparisons fixed before testing, we compute the difference in success rate with
a hierarchical paired bootstrap (10{,}000 replicates) that resamples training seeds and, jointly for both
configurations, the 100 start positions; single models on the same starts are compared with an exact McNemar
test. $p$-values are corrected with the Holm procedure~\citep{holm1979}. The nine planned ALOHA comparisons form
a separate family with their own correction, so adding the second task leaves the PushT tests unchanged; two
comparisons added after seeing results (the effect of image resolution and the codec test in \cref{sec:aloha}) are
reported as exploratory, without correction, as is the comparison of 8 and 100 executed actions for ACT on PushT.
Unless marked as exploratory or uncorrected, every $p$-value in the text is Holm-corrected within its family. The ACT
runs on PushT and the blur rule applied to PushT
(\cref{sec:equal-time,sec:aloha}) were added later to complete the comparison grid; their four comparisons form a
third family with its own correction, and the blur prediction (no effect) was fixed before its runs. Five
comparisons from three later controls (ALOHA under test-time perturbations, the blur width, ACT with a shorter chunk)
form a fourth family; the main prediction among them (the blur makes the frozen recipe more robust to pixel noise)
was fixed before the runs, and three further comparisons are reported as exploratory. The blur test on ALOHA
insertion forms a fifth family of two comparisons (success as the primary measure, the highest task stage reached as
the secondary one), with the decision rule fixed and published before its results.

\paragraph{Hardware and software.}
Main runs and all latency measurements use a laptop with an NVIDIA RTX~4060 Laptop GPU (8\,GB), under WSL2.
Additional seeds and the unfrozen SmolVLA variants, which do not fit into 8\,GB, were trained on an NVIDIA GPU
with 48\,GB of memory; unfreezing the vision encoder alone needs 14.8\,GiB (15.9\,GB) at batch size 32, so it needs a GPU with
more than 16\,GB or a smaller batch. Software: LeRobot~0.7.0~\citep{cadene2024lerobot}, PyTorch~2.15, Python~3.12.

\section{Results on PushT}
\label{sec:results}

\subsection{Equal steps and data scaling}
\label{sec:equal-steps}
\Cref{tab:equal-steps} compares both policies at the same budget of 20k steps and batch size 32, with all,
half and a tenth of the demonstrations. With all 206 demonstrations SmolVLA reaches $42\%\pm3$ against
$10\%\pm4$ for Diffusion Policy trained from scratch, a difference of $+32$ points (95\% interval $[+23,+42]$,
Holm-corrected $p<0.001$). With 103 demonstrations the gap remains clear ($33\%\pm10$ vs.\ $12\%\pm3$;
$+21$ points $[+8,+34]$, $p=0.011$). SmolVLA also learns much faster: after 10k steps it already succeeds in
26--31\% of the episodes, while Diffusion Policy is still close to 0\%. With 21 demonstrations neither policy
works (2--4\%).

Two observations explain the shape of these curves. First, Diffusion Policy is limited by training, not by
data, at this budget: its success is the same with 103 and 206 demonstrations, its coverage keeps rising
steeply, and the pretrained reference reaches 63\% after 200k steps at batch size 64. It must learn to
\emph{see} the block and its pose from scratch before it can learn to push, whereas SmolVLA's pretrained
encoder provides features that are usable from the first step, although, as \cref{sec:frozen} shows, far from
ideal for this domain. Second, with 21 demonstrations both policies memorise
the training trajectories: their training losses fall to 0.011 (Diffusion Policy) and 0.012 (SmolVLA),
far below SmolVLA's 0.060 on all demonstrations at the same number of steps, without generalising to new start positions.

\begin{table}[t]
  \centering
  \small\setlength{\tabcolsep}{4pt}
  \caption{Success rate (\%) at equal training steps (batch 32), mean $\pm$ standard deviation over three
  training seeds (one seed for 21 demonstrations). 100 evaluation episodes per run.}
  \label{tab:equal-steps}
  \begin{tabular}{lcccc}
    \toprule
    & \multicolumn{2}{c}{Diffusion Policy (from scratch)} & \multicolumn{2}{c}{SmolVLA (default recipe)} \\
    \cmidrule(lr){2-3}\cmidrule(lr){4-5}
    Demonstrations & 10k steps & 20k steps & 10k steps & 20k steps \\
    \midrule
    21 (10\%)  & 4         & 4              & 0              & 2 \\
    103 (50\%) & $0\pm1$   & $12\pm3$       & $26\pm5$       & $33\pm10$ \\
    206 (100\%)& $1\pm2$   & $10\pm4$       & $31\pm2$       & $\mathbf{42\pm3}$ \\
    \midrule
    \multicolumn{5}{l}{\small Reference: pretrained \texttt{lerobot/diffusion\_pusht} (200k steps, batch 64): 63\%} \\
    \bottomrule
  \end{tabular}
\end{table}

\begin{figure}[t]
  \centering
  \includegraphics[width=0.55\linewidth]{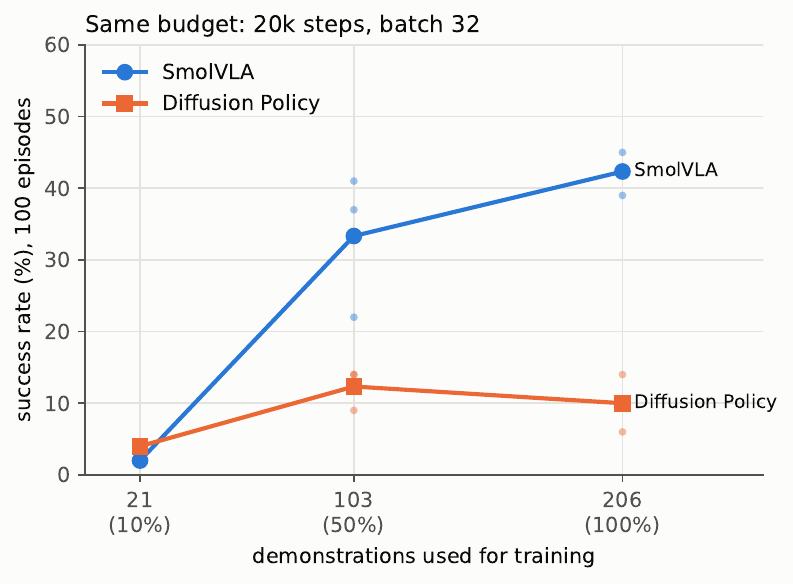}
  \caption{Success rate vs.\ number of demonstrations at the same budget (20k steps, batch 32). Lines: mean
  over training seeds; dots: single seeds. 100 evaluation episodes per point.}
  \label{fig:data-scaling}
\end{figure}

\subsection{Equal training cost}
\label{sec:equal-time}
Training steps are not a fair currency: a SmolVLA step is more expensive than a Diffusion Policy step, and the
unfrozen variants more so. Measured alone on the same 48\,GB GPU at batch size 32, one step takes 0.072\,s for
Diffusion Policy, 0.277\,s for frozen SmolVLA ($3.8\times$), 0.481\,s with the vision encoder unfrozen ($6.7\times$)
and 0.509\,s with everything unfrozen ($7.1\times$); ACT takes 0.055\,s ($0.76\times$). On the laptop GPU the frozen ratio is the same ($3.8\times$;
0.21 vs.\ 0.80\,s), so we express training cost in Diffusion-Policy-step equivalents, which transfer across hardware
better than hours. To cover equal budgets we train Diffusion Policy for 140k steps, frozen SmolVLA for 40k steps
and ACT for 200k steps, each with its learning-rate schedule over the full run.

\begin{figure}[t]
  \centering
  \includegraphics[width=0.8\linewidth]{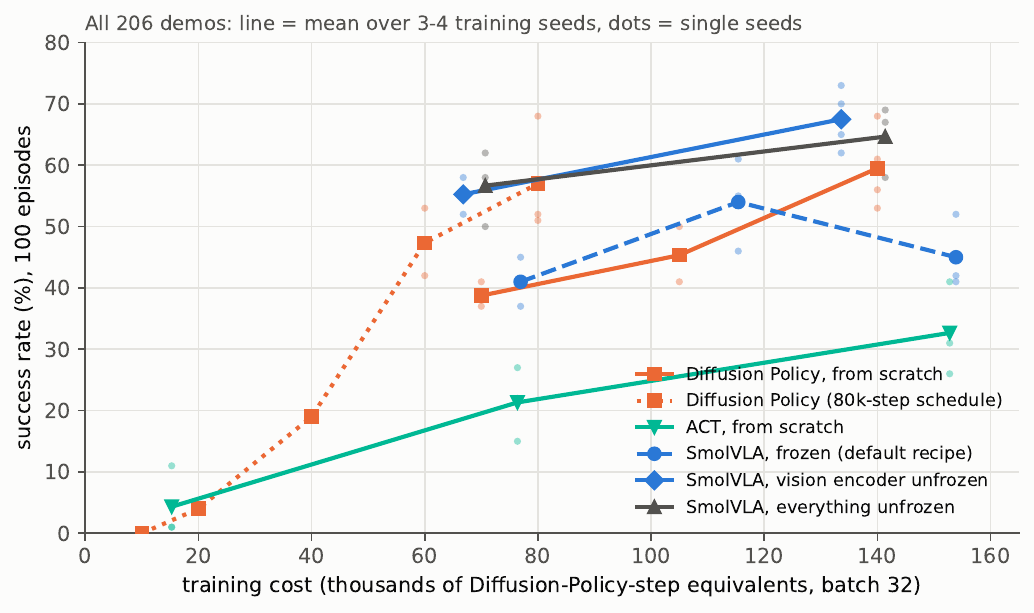}
  \caption{Success rate vs.\ training cost in Diffusion-Policy-step equivalents (per-step costs measured alone on
  the same GPU, batch 32), all 206 demonstrations. Lines: mean over training seeds (three or four); dots: single seeds. The dotted line is Diffusion Policy trained on an
  80k-step schedule (equal wall-clock time on the laptop); its points before 60k steps have a single seed. Each
  curve shows the evaluated checkpoints of one run whose learning rate decays over its full length (constant for ACT).}
  \label{fig:equal-cost}
\end{figure}

\Cref{fig:equal-cost} and \cref{tab:equal-cost} compare the five policies at about 70k and 140k step equivalents
(about 1.4 and 2.8 hours on the 48\,GB GPU). At both budgets the two SmolVLA variants whose vision encoder is trained as well (only the vision
encoder and the action expert, the vision-only variant, or everything unfrozen) are ahead. Diffusion Policy and frozen SmolVLA are level at 70k equivalents ($39\%\pm2$ vs.\ $41\%\pm4$), and
Diffusion Policy is ahead at 140k: there the vision-only variant reaches $68\%\pm5$ and Diffusion Policy $60\%\pm7$
(four seeds each), frozen SmolVLA $45\%\pm6$ (three seeds). Neither gap at 140k is significant after Holm correction (vision-only vs.\
Diffusion Policy $+8$ points $[-3,+19]$, Holm-corrected $p=0.32$; Diffusion Policy vs.\ frozen SmolVLA $+15$
$[+2,+27]$, $p=0.12$); a fourth seed narrowed the first gap rather than widening it, so we claim only that each
is not worse than the next; the ordering itself is not statistically established. The frozen default recipe plateaus early (41\%, 54\% and 45\% at 20k, 30k and
40k steps), whereas Diffusion Policy keeps improving. At 70k equivalents, Diffusion Policy is evaluated in the
middle of its 140k-step schedule; a run planned for that budget does better (47\% at 60k and 57\% at 80k steps
with an 80k-step schedule), which is in line with the laptop comparison at equal wall-clock time, where Diffusion
Policy after 80k steps matches frozen SmolVLA after 20k ($57\%\pm10$ vs.\ $42\%\pm3$; $+15$ points $[+1,+29]$, not
significant after correction).

ACT, the second specialist, is behind every other policy at both budgets: $21\%\pm6$ at 100k steps and $33\%\pm8$ at
200k ($\approx$76k and 153k equivalents; Diffusion Policy vs.\ ACT at $\approx$140k: $+27$ points $[+14,+39]$,
Holm-corrected $p<0.001$). At equal steps it is level with Diffusion Policy ($4\%\pm6$ vs.\ $10\%\pm4$ at 20k; $-6$
points $[-14,+3]$). Like Diffusion Policy it is still improving at the end, and with its default of executing all
100 predicted actions before replanning it fails at every checkpoint (0--2\%; 8 vs.\ 100 actions at 200k: $+31$ points
$[+22,+42]$, exploratory). Its recipe was tuned for ALOHA, where it is among the best policies (\cref{sec:aloha}); on
PushT, with default hyperparameters, it is the weakest. A shorter chunk does not change this: predicting 16 actions,
like Diffusion Policy, ACT reaches $13\%\pm2$, $36\%\pm1$ and $38\%\pm1$ at 20k, 100k and 200k steps, still well behind
Diffusion Policy at equal cost ($+22$ points $[+11,+33]$, Holm-corrected $p=0.002$).

\begin{table}[t]
  \centering
  \small\setlength{\tabcolsep}{4pt}
  \caption{Success rate (\%) at equal training cost, all 206 demonstrations, mean $\pm$ standard deviation over training
  seeds (four for Diffusion Policy and the vision-only variant, three otherwise). ACT has a constant learning rate,
  so its checkpoints come from one 200k-step run. In brackets: training steps (cost in
  thousands of Diffusion-Policy-step equivalents).}
  \label{tab:equal-cost}
  \begin{tabular}{lcc}
    \toprule
    Policy & $\approx$70k step equivalents & $\approx$140k step equivalents \\
    \midrule
    Diffusion Policy, from scratch          & $39\pm2$ \;(70k; 70) & $60\pm7$ \;(140k; 140) \\
    ACT, from scratch                       & $21\pm6$ \;(100k; 76) & $33\pm8$ \;(200k; 153) \\
    SmolVLA, frozen (default recipe)        & $41\pm4$ \;(20k; 77) & $45\pm6$ \;(40k; 154) \\
    SmolVLA, vision encoder unfrozen        & $55\pm3$ \;(10k; 67) & $\mathbf{68\pm5}$ \;(20k; 134) \\
    SmolVLA, everything unfrozen            & $\mathbf{57\pm6}$ \;(10k; 71) & $65\pm6$ \;(20k; 141) \\
    \bottomrule
  \end{tabular}
\end{table}

\subsection{What limits SmolVLA: the frozen vision encoder}
\label{sec:frozen}
The pretrained vision encoder, trained on natural images, does not transfer to PushT's small synthetic images until
it is adapted. Once adapted, it gives the best policies in the study, is robust to perturbations it never saw, and
helps with fewer demonstrations (\cref{tab:frozen}).

\paragraph{Which part to unfreeze.} With everything else unchanged, we unfreeze parts of SmolVLA. Unfreezing the
language model changes nothing (38\%). Unfreezing the vision encoder raises success from 42\% to $69\%\pm4$ (vision
encoder and action expert trainable, the vision-only variant) and $65\%\pm6$ (everything unfrozen; $+22$ points over
the default, $[+10,+34]$, $p=0.006$); we call these the two \emph{adapted} variants. The language model adds nothing
on top (vision-only vs.\ fully unfrozen $+5$ points $[-6,+16]$, uncorrected $p=0.40$, exploratory), with 207M fewer
trainable parameters, plausibly because PushT's single, fixed instruction gives it nothing to adapt to.

\paragraph{Robustness.} The default recipe is fragile: under Gaussian pixel noise its success collapses to $1\%\pm1$,
while Diffusion Policy keeps $49\%\pm6$ ($+48$ points $[+38,+58]$, $p<0.001$); darker images hurt both (10--13\%).
The adapted variants keep 54--61\% under both perturbations, although they never saw them in training.

\paragraph{Less data, more compute.} With 103 demonstrations the vision-only variant reaches 49\% (one seed), against
$33\%\pm10$ for frozen SmolVLA and $12\%\pm3$ for Diffusion Policy; with 21 it still fails (2\%). The price is
memory and compute: 14.8\,GiB of GPU memory at batch size 32, more than the 8\,GB laptop GPU, and $1.7\times$ the
cost per step of the default recipe (\cref{sec:equal-time}).

\begin{table}[t]
  \centering
  \small\setlength{\tabcolsep}{4pt}
  \caption{Which part of SmolVLA to train, and robustness to test-time perturbations never seen in training.
  Success rate (\%) after 20k steps (Diffusion Policy: 80k steps, and the pretrained reference), all 206
  demonstrations, mean $\pm$ standard deviation over training seeds (number of seeds in brackets; a fourth
  vision-only seed, evaluated clean only, is included in \cref{tab:equal-cost}).}
  \label{tab:frozen}
  \begin{tabular}{lrccc}
    \toprule
    Policy & Trainable & Clean & Dark ($\times0.6$) & Noise ($\sigma=25$) \\
    \midrule
    SmolVLA, action expert only (default) (3) & 100M & $42\pm3$ & $12\pm6$ & $1\pm1$ \\
    SmolVLA, + language model (1)             & 306M & 38 & 21 & 0 \\
    SmolVLA, + vision encoder (3)             & 186M & $\mathbf{69\pm4}$ & $\mathbf{54\pm4}$ & $\mathbf{61\pm9}$ \\
    SmolVLA, everything unfrozen (3)          & 393M & $65\pm6$ & $\mathbf{54\pm4}$ & $57\pm4$ \\
    \midrule
    Diffusion Policy, from scratch, 80k steps (3) & 263M & $57\pm10$ & $10\pm7$ & $49\pm6$ \\
    Diffusion Policy, pretrained (1)              & 263M & 63 & 13 & 60 \\
    \bottomrule
  \end{tabular}
\end{table}

\subsection{Instructions}
\label{sec:instructions}
Every PushT demonstration carries the same instruction, so the text contains no information about the task.
SmolVLA nevertheless depends on it: changing the sentence at test time can make it fail, and training with varied
instructions removes most of this dependence (\cref{tab:instructions}).

\paragraph{The instruction is load-bearing.} With the training sentence the default SmolVLA reaches 43\%; with an
empty instruction 0\%, and with the environment identifier ``PushT-v0'' 1\%, although image and state are
identical. Paraphrases mostly work but cost about ten points (33\% on average over four held-out sentences). The
reason is architectural: inside the language model the image tokens attend to the text tokens, so a different
instruction changes the visual features the action expert relies on.

\paragraph{A deployment pitfall.} This is not a curiosity: in our first evaluations LeRobot's vector environment
silently passed the environment identifier as instruction, because the PushT environment defines none, and SmolVLA
scored close to 0\% until we traced the cause. The same sensitivity can be exploited deliberately:
\citet{buhler2026imperio} plant a trigger word in a few poisoned SmolVLA episodes and drive success to 0\%.

\paragraph{Remedy: varied instructions in training.} The standard remedy from language modelling is to vary the
prompt during training. We fine-tune SmolVLA again with the same data and budget, but each training sample
receives one of ten paraphrases, or an empty instruction with probability 0.1 (analogous to condition dropout in
classifier-free guidance); images, states and actions are unchanged. This removes the collapse (empty instruction
35\%, ``PushT-v0'' 32\%) at no significant cost on the original sentence (42\%, two seeds). On the four held-out
paraphrases, never used in training, the gain for seed 1000 ($+7$ points $[+1,+13]$, uncorrected McNemar $p=0.03$)
is not significant after Holm correction ($p=0.12$). On a single task the model most likely learns to rely
\emph{less} on the text rather than to understand it better; in a multi-task setting, instruction augmentation
would have to coexist with actually using the instruction.

\begin{table}[t]
  \centering
  \small\setlength{\tabcolsep}{4pt}
  \caption{SmolVLA with different instructions at test time (all demonstrations, 20k steps, same 100 start
  positions). Success rate (\%); varied-instruction training: mean of two seeds.}
  \label{tab:instructions}
  \begin{tabular}{lcc}
    \toprule
    Instruction at test time & Trained on one sentence & Trained with varied instructions \\
    \midrule
    Training sentence                          & 43 & 42 \\
    Held-out paraphrases (mean of 4)           & 33 & 40 \\
    ``PushT-v0'' (environment identifier)      & 1  & 32 \\
    Empty                                      & 0  & 35 \\
    \bottomrule
  \end{tabular}
\end{table}

\subsection{Inference settings and latency}
\label{sec:inference}
Settings that require no retraining change the results as much as the training choices above, and they decide
the inference cost (\cref{tab:inference}). With default settings SmolVLA looks faster than Diffusion Policy; once
both are tuned, they are equally fast on the GPU, and on the CPU only Diffusion Policy is fast enough.

\paragraph{Settings without retraining.} Executing SmolVLA's whole 50-action chunk before replanning, its configured
default, drops success from 43\% (8 executed actions) to 10\%: open-loop execution for five seconds is too long on
this contact-rich task. Halving the flow-matching steps from 10 to 5 costs nothing (43\%), while 2 steps cost 15
points: the learned flow is close to straight, but not straight enough for two Euler steps. For Diffusion Policy,
replacing the 100-step DDPM sampler by DDIM~\citep{song2021ddim} with 10 steps leaves success unchanged within
noise (61\% vs.\ 63\%; McNemar $p=0.87$, although the interval $[-14,+10]$ does not exclude a moderate loss).

\paragraph{Latency.} We time one action chunk at batch size~1 on the laptop GPU and on the CPU limited to four
threads, as a proxy for an edge computer. A chunk must take less than 800\,ms to keep up with 8 executed actions at
10\,Hz. With its default sampler Diffusion Policy needs 2.0\,s on the GPU and misses this budget, while SmolVLA
needs 0.7\,s. Once the step counts of both are tuned, Diffusion Policy with DDIM and 10 steps needs 212\,ms on the
GPU and SmolVLA with 5 flow steps 263\,ms, both at unchanged success. On the CPU only Diffusion Policy with DDIM
meets the budget (530\,ms, against 5.4\,s for SmolVLA), because SmolVLA's single pass through the vision-language
model dominates its cost there. SmolVLA's apparent speed advantage in the default configuration was therefore an
artefact of Diffusion Policy's default sampler.

\paragraph{FLOPs do not predict latency.} A profile of one chunk on the GPU shows that SmolVLA launches about
14{,}000 small kernels and keeps the GPU busy for only 13\% of the wall time: at batch size~1 it is limited by
kernel launch and Python overhead. Diffusion Policy keeps the GPU busy, but 54\% of its GPU time goes to cuDNN
memory-layout conversions rather than convolutions; enabling \texttt{cudnn.benchmark} does not remove them. Both
policies would benefit from compilation or export (\texttt{torch.compile}, TensorRT), and SmolVLA from
asynchronous inference~\citep{shukor2025smolvla}, which overlaps the computation of the next chunk with the
execution of the current one. bf16 helps little for either policy.

\begin{table}[t]
  \centering
  \small\setlength{\tabcolsep}{4pt}
  \caption{Inference settings (no retraining) and latency per action chunk at batch size~1. Success rate (\%)
  on 100 episodes (seed-1000 models; Diffusion Policy: pretrained model). Latency: median on a laptop
  RTX~4060 GPU (fp32) and on a CPU limited to 4 threads. A chunk must take $<800$\,ms (8 actions at 10\,Hz).}
  \label{tab:inference}
  \begin{tabular}{llcrrr}
    \toprule
    Policy & Setting & Success & GFLOPs & GPU (ms) & CPU (ms) \\
    \midrule
    \multirow{4}{*}{SmolVLA} & 10 flow steps, 8 executed actions & 43 & 358 & 685 & 6236 \\
                             & 10 flow steps, 50 executed actions$^{*}$ & 10 & 358 & 685 & 6236 \\
                             & 5 flow steps                       & 43 & 305 & 263 & 5416 \\
                             & 2 flow steps                       & 28 & 273 & 213 & 4757 \\
    \midrule
    \multirow{5}{*}{Diffusion Policy} & DDPM, 100 steps (default) & 63 & 235 & 2017 & 4565 \\
                                      & DDPM, 50 steps  & 62 & 118 & 1030 & 2524 \\
                                      & DDIM, 50 steps  & 68 & 118 & 1023 & 2531 \\
                                      & DDIM, 20 steps  & 60 & 48 & 413 & 969 \\
                                      & DDIM, 10 steps  & 61 & 25 & \textbf{212} & \textbf{530} \\
    \bottomrule
    \multicolumn{6}{l}{\footnotesize $^{*}$Same chunk cost; with 50 instead of 8 executed actions the cost per action is
    $6\times$ lower (14\,ms on the GPU).}
  \end{tabular}
\end{table}

\section{Results on ALOHA transfer cube}
\label{sec:aloha}
\subsection{Main comparison}
\label{sec:aloha-main}
On PushT the frozen vision encoder was SmolVLA's main limitation. ALOHA's observations are rendered 3D scenes at
$480\times640$, much closer to the natural images the encoder was pretrained on than PushT's $96\times96$ 2D
renderings. \Cref{tab:aloha} shows the result over three seeds. Here the frozen default recipe already works: it
reaches $74\%\pm1$, level with ACT ($75\%\pm5$; difference $-1$ point $[-11,+9]$, $p=1.0$), the policy designed for
this task, and our ACT runs match the LeRobot reference checkpoint (77\%). Unfreezing the vision encoder, which on
PushT added 27 points, adds nothing ($76\%\pm1$; $+1$ point $[-8,+11]$, $p=1.0$). At equal training steps Diffusion
Policy is behind ($62\%\pm3$; frozen SmolVLA $+13$ points $[+3,+23]$, $p=0.10$; uncorrected $0.01$), but its 20k steps
cost only about half as much as a SmolVLA run. At equal cost it does not catch up, unlike on PushT: trained on a
60k-step schedule, it reaches $67\%\pm4$ after 40k steps ($\approx$6{,}100\,s, close to the 5{,}500\,s of a frozen SmolVLA run) and
$65\%\pm11$ after 60k ($\approx$9{,}100\,s, close to the 9{,}600\,s of the unfrozen run). SmolVLA stays ahead, frozen by $7$ points
$[-3,+18]$ and unfrozen by $11$ points $[-3,+25]$, though neither difference is significant ($p=0.64$ for both).

The chunk length matters again, this time measured in time rather than steps: executing 8 actions per chunk (0.16\,s
at 50\,Hz) instead of 40 (0.8\,s) costs SmolVLA 16 points, frozen ($59\%\pm9$ vs.\ $74\%\pm1$; $[+2,+28]$) and
unfrozen alike ($60\%\pm2$ vs.\ $76\%\pm1$). With 8 actions the policy replans 50 times per episode instead of 10, and
its successive chunks need not agree; executing the duration that worked on PushT transfers, the step count does not.

\begin{table}[t]
  \centering
  \small\setlength{\tabcolsep}{4pt}
  \caption{ALOHA transfer cube (50 demonstrations, 100 evaluation episodes on fixed start positions). Success rate (\%)
  per training seed and mean $\pm$ standard deviation; training cost per run measured alone on the 48\,GB GPU. ACT and
  Diffusion Policy are trained from scratch; the 40k and 60k Diffusion Policy rows are checkpoints of one 60k-step
  schedule. SmolVLA executes 40 actions per chunk (in brackets: 8 actions).}
  \label{tab:aloha}
  \begin{tabular}{lcccr}
    \toprule
    Policy & Steps & Seeds 1000/2000/3000 & Mean & Cost (s) \\
    \midrule
    ACT                              & 100k & 79 / 70 / 76 & $75\pm5$ & 6{,}700 \\
    ACT, LeRobot reference           & 100k & 77           & 77       & -- \\
    Diffusion Policy                 & 20k  & 61 / 59 / 65 & $62\pm3$ & 3{,}000 \\
    Diffusion Policy                 & 40k  & 72 / 64 / 65 & $67\pm4$ & 6{,}100 \\
    Diffusion Policy                 & 60k  & 77 / 59 / 58 & $65\pm11$ & 9{,}100 \\
    SmolVLA, frozen (default)        & 20k  & 74 / 75 / 74 & $74\pm1$ \;($59\pm9$) & 5{,}500 \\
    SmolVLA, vision encoder unfrozen & 20k  & 75 / 75 / 77 & $\mathbf{76\pm1}$ \;($60\pm2$) & 9{,}600 \\
    \bottomrule
  \end{tabular}
\end{table}

\subsection{Image domain, not resolution}
\label{sec:aloha-domain}
The two tasks differ in more than their images (3D vs.\ 2D, 14 vs.\ 2 action dimensions, 50 vs.\ 206 demonstrations,
50 vs.\ 10\,Hz). One difference we can remove: we retrain both SmolVLA variants on ALOHA with every image first
downsampled to $72\times96$ (area averaging, aspect ratio kept), so that SmolVLA's resize to $512\times512$ upscales it
by the same factor as PushT's $96\times96$ images; the change is applied identically in training and evaluation.
At PushT's resolution the frozen encoder still suffices: unfreezing it does not help ($82\%\pm1$ vs.\ frozen
$89\%\pm2$; $-7$ points $[-15,+1]$, $p=0.53$). The frozen-encoder limitation found on PushT is therefore not a matter
of image size but of what the images show: on rendered 3D scenes closer to the encoder's pretraining data, the frozen
recipe matches the task-specific specialist, and adapting the encoder is unnecessary.

\begin{figure}[t]
  \centering
  \includegraphics[width=0.8\linewidth]{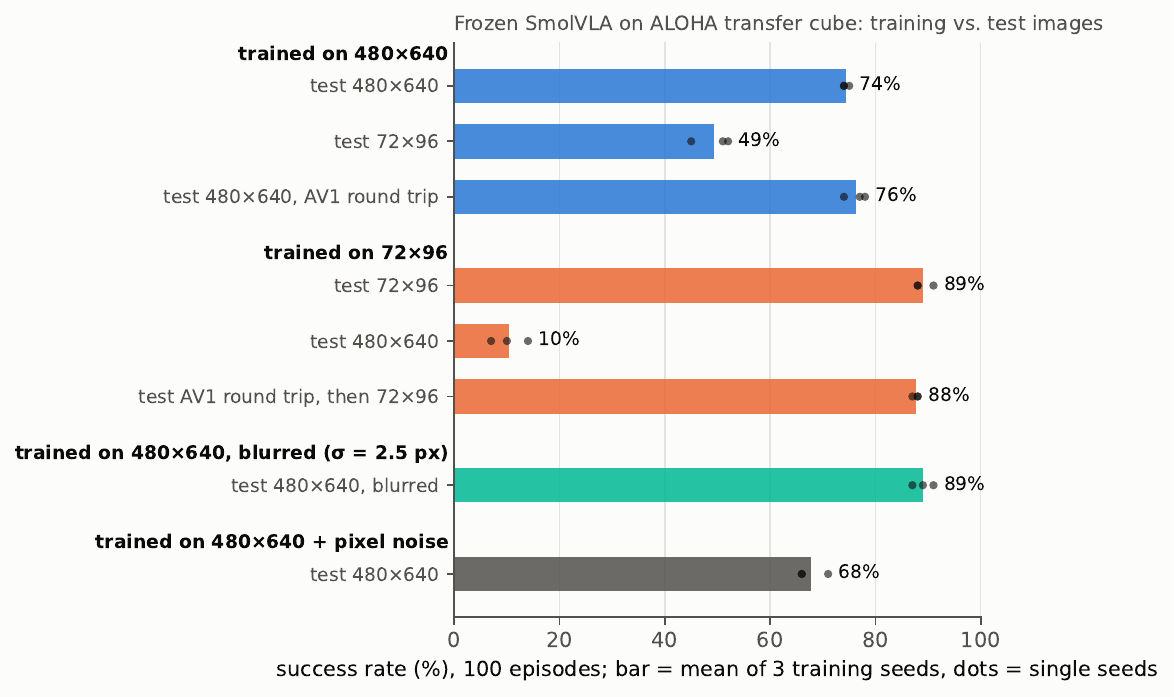}
  \caption{Frozen SmolVLA on ALOHA transfer cube: success rate for each combination of training and test images
  (bar: mean of three training seeds; dots: single seeds; 100 episodes each, 40 actions per chunk). $72\times96$
  images are downsampled from the $480\times640$ renders before SmolVLA's resize to $512\times512$; the blur
  ($\sigma=2.5$\,px) is applied in training and evaluation; the AV1 round trip uses the dataset's encoder settings;
  pixel noise ($\sigma=0.02$) is added in training only.}
  \label{fig:aloha-res}
\end{figure}

\subsection{Blurring the input helps the frozen encoder}
\label{sec:aloha-blur}
Blurring the input, in training and evaluation alike, raises frozen SmolVLA from 74\% to 89\%
(\cref{tab:aloha-blur}). The blur removes fine pixel detail that dominates the frozen features but carries no
task information.

\begin{table}[t]
  \centering
  \small\setlength{\tabcolsep}{4pt}
  \caption{Frozen SmolVLA on ALOHA transfer cube with different image treatments, applied in training and evaluation
  (codec round trip: evaluation only); bottom: the planned blur on ALOHA insertion. Success rate (\%), mean $\pm$ standard deviation over three training seeds,
  100 episodes each; difference to full resolution with 95\% interval, paired over seeds and start positions.
  $p$: Holm-corrected, except where marked exploratory (expl.).}
  \label{tab:aloha-blur}
  \begin{tabular}{lccc}
    \toprule
    Images & Success & Difference & $p$ \\
    \midrule
    Full resolution, $480\times640$ (default)        & $74\pm1$ & --- & --- \\
    Low resolution, $72\times96$                     & $\mathbf{89\pm2}$ & $+15\;[+7,+23]$ & $<0.001$ (expl.) \\
    Blur, $\sigma=1.25$\,px                          & $86\pm3$ & $+11\;[+3,+20]$ & $0.012$ \\
    Blur, $\sigma=2.5$\,px (planned)                 & $\mathbf{89\pm2}$ & $+15\;[+7,+23]$ & $0.004$ \\
    Blur, $\sigma=5$\,px                             & $88\pm2$ & $+14\;[+5,+23]$ & $0.004$ \\
    \midrule
    Pixel-noise augmentation, $\sigma=0.02$          & $68\pm3$ & $-7\;[-15,+2]$ & $0.64$ \\
    Codec round trip on the test images              & $76\pm2$ & $+2\;[-5,+9]$ & $0.57$ (expl.) \\
    \midrule
    \multicolumn{4}{l}{\emph{ALOHA insertion}} \\
    Full resolution, $480\times640$ (default)        & $16\pm3$ & --- & --- \\
    Blur, $\sigma=2.5$\,px (planned)                 & $\mathbf{23\pm2}$ & $+7\;[-1,+15]$ & $0.24$ \\
    \bottomrule
  \end{tabular}
\end{table}

\paragraph{How we found it.} By accident: the frozen recipe is better at low resolution than at full resolution
(\cref{tab:aloha-blur,fig:aloha-res}). Three observations narrow down why. (i)~The gain comes from training, not
from the test images: swapping the resolution between training and evaluation hurts in both directions ($49\%$ and
$10\%$). (ii)~Low resolution loses no task information: a linear probe on the frozen image features, cross-validated
across demonstrations, predicts the 14 joint positions equally well at both resolutions (held-out $R^2=0.88$ and
$0.89$). (iii)~At full resolution the frozen features are dominated by fine pixel detail: Gaussian pixel noise of
$\sigma=0.02$ moves them $1.6\times$ as far as 0.1\,s of real motion (median cosine distance), at low resolution only $0.2\times$.

\paragraph{The blur test.} This suggests that what helps is removing fine detail, not reducing the image size. We
test it with a Gaussian blur at full resolution, $\sigma=2.5$\,px, chosen before the runs so that its half-power
frequency matches the Nyquist frequency of $72\times96$. At the feature level the blur behaves like the downsampling
(noise moves the features $0.3\times$ as far as real motion; probes unchanged). In closed loop it reproduces the full
gain while keeping the $480\times640$ pixel grid ($+15$ points, planned before the runs). The width is not critical:
half and double the width give $+11$ and $+14$ points, so most of the gain appears with the weakest blur.

\paragraph{What does not explain it.} Pixel-noise augmentation, the usual remedy for sensitivity to small input
changes, adds such detail instead of removing it and does not help. Nor does a mismatch between the dataset's video
codec and the simulator's raw renders: the AV1 round trip, invisible in pixels (mean change $0.4/255$), moves full-resolution features
$0.8\times$ as far as real motion, but applying it to the test images, which removes the mismatch, leaves success
unchanged.

\paragraph{A prediction confirmed on PushT.} PushT's $96\times96$ images are already at the resolution this filter
keeps, so we predicted before the runs that the same rule, scaled to the image width ($\sigma=0.375$\,px), would have
no effect. It has none: $44\%\pm2$ vs.\ $42\%\pm3$ at 20k steps and $47\%\pm6$ vs.\ $45\%\pm6$ at 40k (both $p=1.0$).

\paragraph{A second ALOHA task.} To test whether the gain is specific to transfer cube, we repeat the planned blur
unchanged on ALOHA insertion, with the same cameras, recipe and seeds, and the decision rule published before the
results. Insertion is harder: LeRobot's ACT checkpoint succeeds in 17\% of the episodes, frozen SmolVLA in
$16\%\pm3$. The blur points the same way as on transfer cube, with every blurred seed above every unblurred one
($23\%\pm2$; $+7$ points $[-1,+15]$, Holm-corrected $p=0.24$), but the gain is smaller and not significant with three
seeds; the highest task stage reached agrees ($+0.17$ of 4 stages $[-0.16,+0.50]$, $p=0.31$). We read this as
consistent with the mechanism, not as a replication.

\paragraph{Interpretation.} Vision models rely on high-frequency components humans barely
perceive~\citep{wang2020highfrequency}. Gaussian augmentation reduces that sensitivity when the encoder is trained
with it~\citep{yin2019fourier}; with a frozen encoder it cannot, so the action expert only sees noisier features.
With a frozen encoder and 50 demonstrations, the action expert does better when the image features carry only the
coarse scene layout; since the fine detail varies with the exact rendering but carries no information the probe
needs, it is a plausible source of the errors that accumulate in closed loop.

\subsection{Robustness}
\label{sec:aloha-robust}
We perturb the test images of the main ALOHA models with the same two perturbations as on PushT (\cref{tab:aloha-robust}).
If the blur works by removing fine detail, a blur-trained model should be less sensitive to pixel noise, which adds such
detail; we fixed this prediction before the runs. Under noise the plain frozen recipe drops from 74\% to $45\%\pm3$,
the blur-trained one keeps $67\%\pm7$ ($+22$ points $[+9,+34]$, Holm-corrected $p=0.003$), and the variant with the
vision encoder unfrozen is the most robust policy, as on PushT ($73\%\pm2$; $+28$ points $[+17,+38]$ over frozen,
$p<0.001$). The frozen encoder thus loses less under noise on ALOHA than on PushT (where it collapses to 0--2\%), but
adapting it, or blurring its input, still makes it markedly more robust. Darker images cost Diffusion Policy 13 points and the
blur-trained variant 9, but barely affect the other SmolVLA variants. ACT, the task's specialist, collapses under noise ($75\%\to13\%$) while keeping
its success in the dark; Diffusion Policy, which trains with random crops, is unaffected by noise.

\begin{table}[t]
  \centering
  \small\setlength{\tabcolsep}{4pt}
  \caption{ALOHA transfer cube under test-time perturbations never seen in training (brightness $\times0.6$; Gaussian
  pixel noise $\sigma=25$ on a 0--255 scale), success rate (\%), mean $\pm$ standard deviation over three training
  seeds, 100 episodes each.}
  \label{tab:aloha-robust}
  \begin{tabular}{lccc}
    \toprule
    Policy & Clean & Dark & Noise \\
    \midrule
    ACT (100k steps)                         & $75\pm5$ & $74\pm9$ & $13\pm1$ \\
    Diffusion Policy (40k steps)             & $67\pm4$ & $54\pm6$ & $67\pm5$ \\
    SmolVLA, frozen                          & $74\pm1$ & $80\pm2$ & $45\pm3$ \\
    SmolVLA, frozen, input blurred           & $\mathbf{89\pm2}$ & $80\pm2$ & $67\pm7$ \\
    SmolVLA, vision encoder unfrozen         & $76\pm1$ & $74\pm1$ & $\mathbf{73\pm2}$ \\
    \bottomrule
  \end{tabular}
\end{table}

\section{Discussion and limitations}
\label{sec:discussion}
\paragraph{Which policy for which constraint.}
On a single narrow task our results suggest a simple rule. With few demonstrations or a small training budget,
the pretrained VLA is the better choice: it learns from the first steps and works with half the data. With its
default frozen recipe, however, it plateaus early, and given enough data and training compute a specialist trained
from scratch catches up; Diffusion Policy is also the only measured policy that runs in real time on a CPU once its sampler is tuned and has no instruction that
can silently break it. If a VLA is used, its vision encoder should be adapted to the target images: this costs
more memory and compute per step, but at equal total compute it is ahead of the specialist (not significantly), and the
adapted variants are the only policies that are robust to both perturbations we tested. Which specialist is chosen matters as much: ACT, among the best policies on ALOHA, is the weakest on PushT with
its default recipe. In every case, the comparison is only fair once the
inference settings of both methods are tuned: a default setting decided the latency ranking in our first
measurement.

\paragraph{Why the frozen encoder fails here.}
PushT's observations are $96\times96$ synthetic renderings, upscaled to $512\times512$ for SmolVLA's encoder. They
are far from the natural images the encoder was pretrained on, so frozen features describe the scene poorly,
and pixel noise, magnified by the upscaling, moves them further. Adapting the encoder fixes both. On ALOHA, whose
rendered 3D scenes are much closer to natural images, the frozen encoder is sufficient: the default recipe matches
ACT and unfreezing the encoder brings nothing, even when ALOHA's images are reduced to PushT's resolution
(\cref{sec:aloha}). Whether to adapt the vision
encoder is therefore a property of the target images rather than of the VLA, and it can be checked cheaply: if the
frozen recipe plateaus well below a specialist, the encoder is the first thing to unfreeze.

\paragraph{A frozen encoder and fine detail.}
Keeping the encoder frozen has a second, less obvious cost on ALOHA: its full-resolution features respond more
strongly to fine pixel detail than to the robot's motion, and an action expert trained on them from 50 demonstrations
succeeds less often in closed loop. Removing the detail with a blur, in training and at test time, raises success by
11--15 points at no cost in task information, compute or resolution, over a fourfold range of filter widths, and makes
the policy more robust to pixel noise at test time; pixel-noise augmentation, the usual remedy for input sensitivity,
does not. For practitioners who keep a pretrained encoder frozen and have few demonstrations, a
low-pass filter on the input is a one-line change worth trying first. We expect the size of the effect to depend on
the images and the encoder; we show it on one task, with a smaller, consistent but not significant gain on a second.

\paragraph{Limitations.}
We study two simulated single-instruction tasks, so the comparison concerns pretraining on narrow tasks, not the
language-conditioned multi-task generalisation VLAs are built for. ALOHA's images are rendered, not real camera
images; the low-resolution runs rule out image size as the cause of the difference between the tasks, but the tasks
still differ in content, action dimension, number of demonstrations and control rate. The ALOHA experiments cover the
main comparison, the resolution analysis and test-time perturbations (no low-data, instruction or latency
experiments), and the blur gain is significant on one task and one encoder only (on ALOHA insertion it points the same way but is
not significant with three seeds; on PushT, as predicted, it has no effect).
All policies use LeRobot's default hyperparameters without tuning, including the learning rate for the unfrozen
SmolVLA variants; ACT's defaults were tuned for ALOHA, so its PushT result may understate a tuned ACT (a shorter
chunk adds only 5 points). Latencies refer to
one laptop; step-cost ratios were measured on one GPU (the frozen-SmolVLA ratio matched the laptop's, but other
hardware may differ). The equal-cost differences between Diffusion Policy and the SmolVLA variants are not significant (four seeds
for the main PushT pair, three otherwise); the language-model-only variant, the partial-unfreezing variants with less
data, the instruction tests and the inference-setting tests have a single seed, the low-data subsets are single draws, and each perturbation has a single strength. All
experiments are in simulation; we do not evaluate on a real robot.

\section{Conclusion}
\label{sec:conclusion}
We asked when a small pretrained VLA pays off on a single narrow task with a consumer GPU. At equal training steps
and with limited data it clearly does. With its default frozen recipe, however, it plateaus, and at equal training
compute a specialist trained from scratch matches it. Adapting only the vision encoder turns SmolVLA into the most
accurate and most robust policy on PushT, ahead of the specialist at equal compute (not significantly). Conversely, the
specialist's apparent inference cost disappears with a standard sampler. On a second task with rendered 3D scenes,
the frozen recipe matches the task's specialist and unfreezing the encoder does not help, even at PushT's image
resolution, so whether to adapt the encoder
depends on the target images; there, blurring the input in training and evaluation raises the frozen recipe from 74\%
to 89\% (on a second ALOHA task, 16\% to 23\%, not significant), while neither the blur nor ACT carries over to PushT. Defaults mislead in
both directions; a
fair comparison has to tune how each method is fine-tuned and run, and has to state what is held equal.

\paragraph{Acknowledgements.}
AI assistants were used for implementation support, experiment management and editing. The author directed the
study, made the design decisions, verified all results and takes full responsibility for the content.

\paragraph{Reproducibility.}
Code, configurations and per-episode results are available at\\\url{https://github.com/nellopai/pusht-vla}.

\bibliographystyle{plainnat}
\bibliography{references}

\begin{thebibliography}{19}
\providecommand{\natexlab}[1]{#1}
\providecommand{\url}[1]{\texttt{#1}}
\expandafter\ifx\csname urlstyle\endcsname\relax
  \providecommand{\doi}[1]{doi: #1}\else
  \providecommand{\doi}{doi: \begingroup \urlstyle{rm}\Url}\fi

\bibitem[Black et~al.(2025)Black, Brown, Driess, Esmail, Equi, Finn, Fusai,
  Groom, Hausman, Ichter, Jakubczak, Jones, Ke, Levine, Li-Bell, Mothukuri,
  Nair, Pertsch, Shi, Tanner, Vuong, Walling, Wang, and
  Zhilinsky]{black2024pi0}
Kevin Black, Noah Brown, Danny Driess, Adnan Esmail, Michael Equi, Chelsea
  Finn, Niccolo Fusai, Lachy Groom, Karol Hausman, Brian Ichter, Szymon
  Jakubczak, Tim Jones, Liyiming Ke, Sergey Levine, Adrian Li-Bell, Mohith
  Mothukuri, Suraj Nair, Karl Pertsch, Lucy~Xiaoyang Shi, James Tanner, Quan
  Vuong, Anna Walling, Haohuan Wang, and Ury Zhilinsky.
\newblock $\pi_0$: A vision-language-action flow model for general robot
  control.
\newblock In \emph{Robotics: Science and Systems (RSS)}, 2025.

\bibitem[Brohan et~al.(2023)]{brohan2023rt2}
Anthony Brohan et~al.
\newblock {RT-2}: Vision-language-action models transfer web knowledge to
  robotic control.
\newblock In \emph{Conference on Robot Learning (CoRL)}, 2023.

\bibitem[B{\"u}hler and Schutera(2026)]{buhler2026imperio}
Stefan B{\"u}hler and Mark Schutera.
\newblock !imperio, {smolVLA}: The implications of data poisoning on open
  source robotics.
\newblock In \emph{KI 2026: Advances in Artificial Intelligence}, 2026.

\bibitem[Cadene et~al.(2024)]{cadene2024lerobot}
Remi Cadene et~al.
\newblock {LeRobot}: State-of-the-art machine learning for real-world robotics
  in {PyTorch}.
\newblock \url{https://github.com/huggingface/lerobot}, 2024.

\bibitem[Chi et~al.(2023)Chi, Xu, Feng, Cousineau, Du, Burchfiel, Tedrake, and
  Song]{chi2023diffusionpolicy}
Cheng Chi, Zhenjia Xu, Siyuan Feng, Eric Cousineau, Yilun Du, Benjamin
  Burchfiel, Russ Tedrake, and Shuran Song.
\newblock Diffusion policy: Visuomotor policy learning via action diffusion.
\newblock In \emph{Robotics: Science and Systems (RSS)}, 2023.

\bibitem[Henderson et~al.(2018)Henderson, Islam, Bachman, Pineau, Precup, and
  Meger]{henderson2018deeprl}
Peter Henderson, Riashat Islam, Philip Bachman, Joelle Pineau, Doina Precup,
  and David Meger.
\newblock Deep reinforcement learning that matters.
\newblock In \emph{AAAI Conference on Artificial Intelligence}, 2018.

\bibitem[Ho et~al.(2020)Ho, Jain, and Abbeel]{ho2020ddpm}
Jonathan Ho, Ajay Jain, and Pieter Abbeel.
\newblock Denoising diffusion probabilistic models.
\newblock In \emph{Advances in Neural Information Processing Systems
  (NeurIPS)}, 2020.

\bibitem[Holm(1979)]{holm1979}
Sture Holm.
\newblock A simple sequentially rejective multiple test procedure.
\newblock \emph{Scandinavian Journal of Statistics}, 6\penalty0 (2):\penalty0
  65--70, 1979.

\bibitem[Kim et~al.(2024)Kim, Pertsch, Karamcheti, Xiao, Balakrishna, Nair,
  Rafailov, Foster, Lam, Sanketi, Vuong, Kollar, Burchfiel, Tedrake, Sadigh,
  Levine, Liang, and Finn]{kim2024openvla}
Moo~Jin Kim, Karl Pertsch, Siddharth Karamcheti, Ted Xiao, Ashwin Balakrishna,
  Suraj Nair, Rafael Rafailov, Ethan Foster, Grace Lam, Pannag Sanketi, Quan
  Vuong, Thomas Kollar, Benjamin Burchfiel, Russ Tedrake, Dorsa Sadigh, Sergey
  Levine, Percy Liang, and Chelsea Finn.
\newblock {OpenVLA}: An open-source vision-language-action model, 2024.

\bibitem[Lipman et~al.(2023)Lipman, Chen, Ben-Hamu, Nickel, and
  Le]{lipman2023flowmatching}
Yaron Lipman, Ricky T.~Q. Chen, Heli Ben-Hamu, Maximilian Nickel, and Matt Le.
\newblock Flow matching for generative modeling.
\newblock In \emph{International Conference on Learning Representations
  (ICLR)}, 2023.

\bibitem[Perez et~al.(2018)Perez, Strub, de~Vries, Dumoulin, and
  Courville]{perez2018film}
Ethan Perez, Florian Strub, Harm de~Vries, Vincent Dumoulin, and Aaron
  Courville.
\newblock {FiLM}: Visual reasoning with a general conditioning layer.
\newblock In \emph{AAAI Conference on Artificial Intelligence}, 2018.

\bibitem[Ross et~al.(2011)Ross, Gordon, and Bagnell]{ross2011dagger}
St{\'e}phane Ross, Geoffrey~J. Gordon, and J.~Andrew Bagnell.
\newblock A reduction of imitation learning and structured prediction to
  no-regret online learning.
\newblock In \emph{International Conference on Artificial Intelligence and
  Statistics (AISTATS)}, pages 627--635, 2011.

\bibitem[Shukor et~al.(2025)Shukor, Aubakirova, Capuano, Kooijmans, Palma,
  Zouitine, Aractingi, Pascal, Russi, Marafioti, Alibert, Cord, Wolf, and
  Cadene]{shukor2025smolvla}
Mustafa Shukor, Dana Aubakirova, Francesco Capuano, Pepijn Kooijmans, Steven
  Palma, Adil Zouitine, Michel Aractingi, Caroline Pascal, Martino Russi,
  Andres Marafioti, Simon Alibert, Matthieu Cord, Thomas Wolf, and Remi Cadene.
\newblock {SmolVLA}: A vision-language-action model for affordable and
  efficient robotics, 2025.

\bibitem[Song et~al.(2021)Song, Meng, and Ermon]{song2021ddim}
Jiaming Song, Chenlin Meng, and Stefano Ermon.
\newblock Denoising diffusion implicit models.
\newblock In \emph{International Conference on Learning Representations
  (ICLR)}, 2021.

\bibitem[Wang et~al.(2020)Wang, Wu, Huang, and Xing]{wang2020highfrequency}
Haohan Wang, Xindi Wu, Zeyi Huang, and Eric~P. Xing.
\newblock High frequency component helps explain the generalization of
  convolutional neural networks.
\newblock In \emph{Conference on Computer Vision and Pattern Recognition
  (CVPR)}, 2020.

\bibitem[Wilson(1927)]{wilson1927}
Edwin~B. Wilson.
\newblock Probable inference, the law of succession, and statistical inference.
\newblock \emph{Journal of the American Statistical Association}, 22\penalty0
  (158):\penalty0 209--212, 1927.

\bibitem[Yin et~al.(2019)Yin, Gontijo~Lopes, Shlens, Cubuk, and
  Gilmer]{yin2019fourier}
Dong Yin, Raphael Gontijo~Lopes, Jonathon Shlens, Ekin~D. Cubuk, and Justin
  Gilmer.
\newblock A fourier perspective on model robustness in computer vision.
\newblock In \emph{Advances in Neural Information Processing Systems
  (NeurIPS)}, 2019.

\bibitem[Zhai et~al.(2023)Zhai, Mustafa, Kolesnikov, and Beyer]{zhai2023siglip}
Xiaohua Zhai, Basil Mustafa, Alexander Kolesnikov, and Lucas Beyer.
\newblock Sigmoid loss for language image pre-training.
\newblock In \emph{International Conference on Computer Vision (ICCV)}, 2023.

\bibitem[Zhao et~al.(2023)Zhao, Kumar, Levine, and Finn]{zhao2023act}
Tony~Z. Zhao, Vikash Kumar, Sergey Levine, and Chelsea Finn.
\newblock Learning fine-grained bimanual manipulation with low-cost hardware.
\newblock In \emph{Robotics: Science and Systems (RSS)}, 2023.

\end{thebibliography}

\end{document}